\documentclass[letterpaper,10pt,journal,twoside]{IEEEtran}      
\usepackage{cite} 
\usepackage{epsf} 
\usepackage{graphicx} 
\usepackage{color} 
\usepackage{amssymb}  
\usepackage{wrapfig}  
\usepackage{mathtools}  
\usepackage{subfigure,bbm} 
\usepackage{amsmath} 
\usepackage{color} 
\usepackage{subcaption}  
\usepackage[font=footnotesize]{caption}  
\usepackage[colorlinks,linkcolor=blue,anchorcolor=blue,citecolor=blue]{hyperref} 
\usepackage{algorithmic} 
\usepackage{array} 
\usepackage{cancel} 
\usepackage{graphicx} 
\usepackage{color}
\usepackage{amssymb} 
\usepackage{wrapfig} 
\usepackage{mathtools} 
\usepackage{color}  
\usepackage{subfigure,bbm} 
\usepackage{amsmath,amsfonts,bm}
\usepackage{xspace}  
\usepackage{algorithm}

{\begin{list}{$\bullet$}{%
    \setlength{\topsep}{0in}
    \setlength{\partopsep}{0in}
    \setlength{\itemsep}{0in}
    \setlength{\parsep}{0in}
    \setlength{\leftmargin}{3.5em}
    \setlength{\rightmargin}{0in}
    \setlength{\itemindent}{0in}
}
}%
{\end{list}}

\def\eqref#1{equation~\ref{#1}}

\def\1{\bm{1}}

\DeclareMathAlphabet{\mathsfit}{\encodingdefault}{\sfdefault}{m}{sl}
\SetMathAlphabet{\mathsfit}{bold}{\encodingdefault}{\sfdefault}{bx}{n}

\def\bxi{\boldsymbol{\xi}}
\def\btau{\boldsymbol{\tau}} 
\def\bomega{\boldsymbol{\omega}} 
\def\btheta{\boldsymbol{\theta}} 
\def\bphi{\boldsymbol{\phi}} 
\def\bmu{\boldsymbol{\mu}} 
\def\bpsi{\boldsymbol{\psi}}

\def\bpi{\boldsymbol{\pi}}

\def\md{\mathcal{D}}

\def\ba{\boldsymbol{a}}

\def\bs{\boldsymbol{s}}  
\def\bz{\boldsymbol{z}}

\def\bo{\boldsymbol{o}}  
  
\def\bm{\boldsymbol{m}}

\def\bxi{\boldsymbol{\xi}}
\def\btau{\boldsymbol{\tau}} 
\def\bomega{\boldsymbol{\omega}} 
\def\btheta{\boldsymbol{\theta}} 
\def\bphi{\boldsymbol{\phi}} 
\def\bmu{\boldsymbol{\mu}}

\def\bpsi{\boldsymbol{\psi}}

\def\bpi{\boldsymbol{\pi}}

\newcommand{\ea}[1]{\begin{equation}\begin{aligned}\centering \small #1 \end{aligned}\end{equation}}

\usepackage{algorithm}
\usepackage{caption}  

\begin{document} 
\title{  
\LARGE\bf  
Generalizable Hip Exoskeleton Control for Community Ambulation via Sim-to-real Reinforcement Learning and Online Optimization
} 

\author{
Zenian~Liang$^{\#}$, 
Zhimin~Hou$^{\#\dag}$~\IEEEmembership{Member,~IEEE}, 
Bin~Li, 
Dian~Zhang, 
and Chenglong~Fu~\IEEEmembership{Member,~IEEE}
\thanks{This work was supported in part by the National Natural Science Foundation of China under Grant 62603321 and  U26D9008.} 
\thanks{Zenian~Liang, Zhimin~Hou, Bin~Li, and Dian~Zhang are with Division of Industrial Data Science~(DIDS), School of Data Science, Lingnan University, Hong Kong.} 
\thanks{Chenglong~Fu is with Department of Mechanical and Energy Engineering, Southern University of Science and Technology, Shenzhen, 518055, China.} 
\thanks{$\#$ The authors contribute equally.} 
\thanks{$\dag$ Corresponding author: Zhimin Hou (e-mail: zhiminhou@ln.edu.hk).}  
}  

\maketitle  
\begin{abstract} 
Providing effective exoskeleton assistance during community ambulation remains challenging due to diverse mechanical energy demands across locomotion modes and frequent mode transitions. 
This paper proposes a framework that integrates sim-to-real reinforcement learning~(RL) and efficient online optimization to achieve generalizable hip exoskeleton control. 
First, five locomotion-specific exoskeleton control policies are learned in musculoskeletal simulation using an energy-aware reward function that can regulate mechanical energy delivery and absorption. 
The pretrained policies are subsequently optimized using limited real-world walking data through a local quadratic critic with paired perturbations. 
Second, a composite exoskeleton control policy is formulated by blending the optimized expert policies through a gating network, which is further optimized using mixed-terrain walking data. 
Experimental results demonstrate the optimized composite policy for providing adaptive assistance and reduce the torque change rate during locomotion transition by 28.7\% and 35.4\% compared with two baseline controllers. 
Furthermore, human-subject experiments involving five able-bodied participants validate an average reduction of 5.25\% in net metabolic rate during community ambulation. \href{https://weed666.github.io/Community-Ambulation/}{Project Page}.  
\end{abstract}  
\vspace{-0.3cm} 
\section{Introduction}\label{sec-intro}  
Community mobility is fundamental to meeting the demands of daily living~\cite{lee2024ai}. 
Lower-limb exoskeletons hold great promise for enhancing human mobility~\cite{molinaro2024estimating}. 
However, most exoskeleton controllers were extensively developed for specific locomotion modes, limiting their applicability beyond laboratory settings. 
Community ambulation typically involves mixed terrains, such as level ground, stairs, and ramps, with frequent transitions between locomotion modes. These locomotion modes impose distinct biomechanical demands, requiring exoskeletons to appropriately regulate mechanical energy delivery and absorption while maintaining smooth assistance during mode transitions. 

Various gait phase-based controllers were investigated to generate locomotion-specific assistive torque profiles aligning with the estimated gait phase~\cite{zhang2024toward}. 
Hierarchical controller were investigated to provide exoskeleton assistance across multiple locomotion modes~\cite{dal2025learning}. 
Alternatively, several control strategies were developed to provide continuous exoskeleton assistance across multiple locomotion modes without explicit gait phase estimation. 
A delayed output feedback controller~(DOFC) was proposed to deliver continuous assistance based on the difference in bilateral leg movements~\cite{lim2019delayed}. 
However, its control parameters, typically require online tuning to accommodate different locomotion modes~\cite{lim2023parametric}. 
Deep learning-based methods have prompted biological joint moment-based~\cite{molinaro2024estimating,molinaro2024task} and joint angle prediction-based controllers~\cite{xiong2026future,liu2026exotraj} to generate adaptive assistive torque commands for multiple locomotion modes. 
Nevertheless, their effectiveness and generalizability remain dependent on the availability and diversity of human training data. 

To reduce the reliance on human data collection and manual parameter tuning, musculoskeletal simulation has emerged as a promising approach for exoskeleton control policies lea~\cite{luo2024experiment,leem2026exoplore}. 
Particularly, reinforcement learning~(RL) enables end-to-end exoskeleton control policies learning, directly mapping measurable observations to assistive torque commands without explicit locomotion mode and gait phase estimation~\cite{barati2026end,end2027yang}. 
Despite these advances, achieving generalizable exoskeleton control policy for community ambulation through RL remains challenging due to the lack of reference. 
However, discrepancies between simulated and real-world human–exoskeleton interactions may compromise the effectiveness of simulation-pretrained policies. 
Direct online optimization in real-world environments remains challenging due to the substantial interaction data typically required by existing RL algorithms.  

\begin{figure*}[t]
\centering 
\setlength{\abovecaptionskip}{-0.06cm}   
\includegraphics[width=1.0\linewidth]{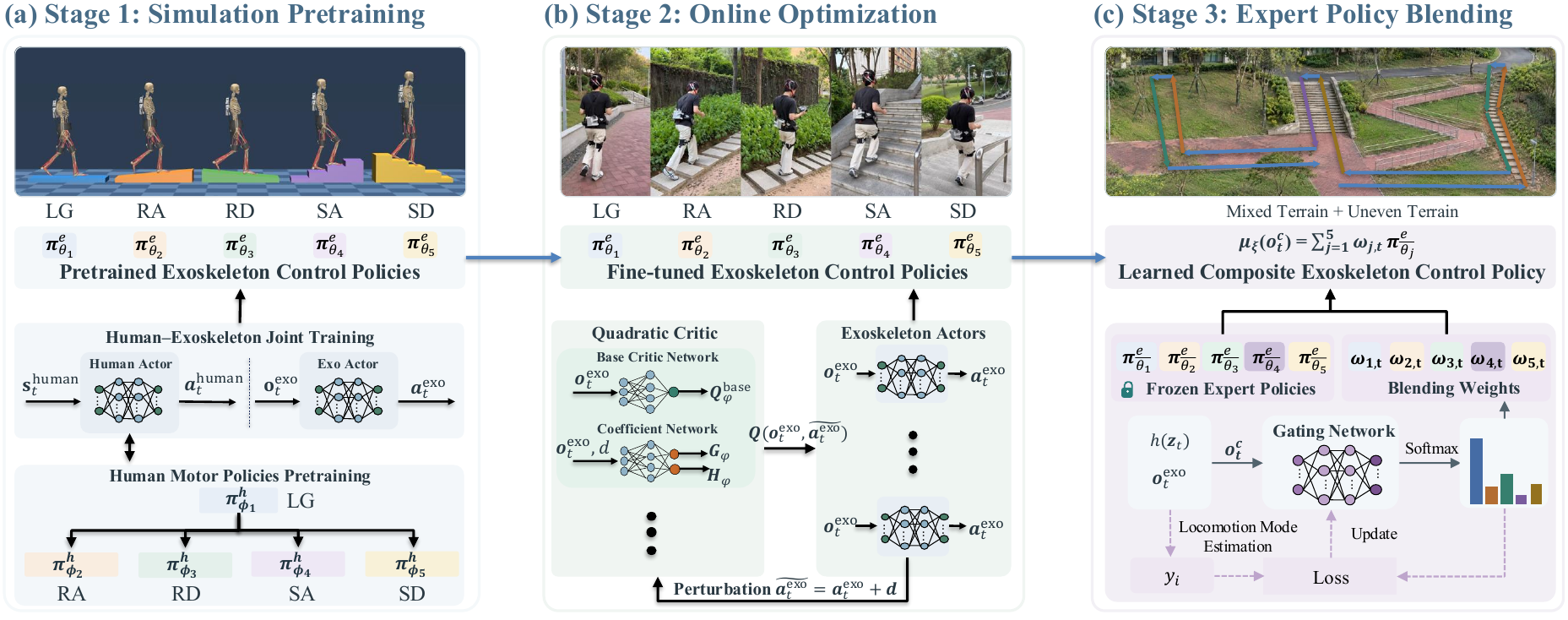} 
\caption{
Overview of the proposed framework for learning a generalizable hip exoskeleton control policy for community ambulation. The framework consists of three stages. First, five locomotion-specific exoskeleton control policies are pretrained in musculoskeletal simulation. Second, the pretrained policies are refined through locomotion-specific online optimization using real-world walking data. Third, a composite exoskeleton control policy is constructed by blending the optimized expert policies through a gating network trained using mixed-terrain walking data. 
} 
\label{fig:method} 
\vspace{-0.7cm}  
\end{figure*}  
This work proposes a framework that integrates sim-to-real RL and efficient online optimization to achieve a generalizable hip exoskeleton control policy for community ambulation. 
We made three core contributions as follows: 
\begin{enumerate}
\item First, five locomotion-specific exoskeleton control policies are learned through joint training with corresponding human motor control policies using musculoskeletal simulation. 
An energy-aware reward function is designed to regulate mechanical energy delivery and absorption according to locomotion-specific mechanical energy demands. 
\item Second, a local quadratic critic with paired action perturbations is developed to efficiently optimize the pretrained policies using limited real-world walking data, thereby mitigating the sim-to-real gap. 
\item Third, a composite exoskeleton control policy is constructed by blending five optimized expert policies through a gating network, which is further optimized using mixed-terrain walking data to preserve locomotion-specific assistance characteristics while accommodating locomotion mode transitions. 
\end{enumerate} 
The composite policy was deployed on physical hip exoskeleton and evaluated through human-subject experiments involving five able-bodied participants. 
\vspace{-0.4cm}    
\section{Related Works}  
\subsection{Exoskeleton Assistance for Multiple Locomotion Modes}\label{subsec-task-agnostic-controller} 
Hierarchical exoskeleton control strategies for multiple locomotion modes rely on high-level controllers for detecting the locomotion modes ~\cite{zhang2024lower,qian2022predictive} and generating locomotion-specific reference used in the mid-level controllers~\cite{chen2024learning},\cite{medrano2023real} to provide desired assistance. 
Especially, deep learning-based methods, including deep neural networks~(DNNs), convolutional neural networks~(CNNs)~\cite{qian2022predictive}, long short-term memory networks~(LSTMs)~\cite{lee2021gaitphase}, and temporal convolutional networks~(TCNs)~\cite{molinaro2024estimating}, have been investigated for the estimation of locomotion modes and gait phase. 
Within hierarchical control architectures, the coordination of locomotion-specific assistance during mode transitions remains sensitive to the accuracy and temporal consistency of locomotion mode recognition and gait phase estimation. 
Additionally, various non-gait-phase based methods based on the estimated biological joint moments and future joint angle were investigated for multiple locomotion modes. 
A TCN was pretrained to predict the hip joint moments for multiple activities and produce assistance torque profiles~\cite{molinaro2024task}. 
Flow matching and a second-order Fourier series were investigated for joint angle prediction and further generate assistance torque profile~\cite{xiong2026future,liu2026exotraj}. 
However, the generalizability of these data-driven control strategies~\cite{zhang2024lower,medrano2023real,qian2022predictive,molinaro2024task,molinaro2024estimating,zhang2024toward} largely depends on the coverage and diversity of human movement datasets. 
\vspace{-0.4cm} 
\subsection{Sim-to-real Learning for Exoskeleton Assistance} 
RL-based methods enable exoskeleton control policy to be learned from the simulated interactions given a reward function of reducing biological moments~\cite{leem2026exoplore} or muscle activations~\cite{luo2024experiment}. 
Its effectiveness depends on the fidelity of simulated human motor behaviors~\cite{leem2026exoplore}. 
A predictive neuromusculoskeletal model integrated with covariance matrix adaptation evolution strategy was applied to generate stable gait~\cite{barati2026end}. 
RL-based human motor control policies have also been pretrained in musculoskeletal simulation to reproduce human locomotion across a range of walking speeds~\cite{li2026learning} and slopes~\cite{park2026learning}. 
Recent studies have demonstrated the feasibility of deploying simulation-pretrained exoskeleton control policies on physical exoskeletons across multiple users and locomotion modes~\cite{luo2024experiment,barati2026end,park2026learning}. 
However, the explicit consideration of locomotion-specific mechanical energy demands in reward design remains underexplored, particularly for community ambulation involving both ascent and descent. 
\vspace{-0.4cm} 
\subsection{Online Optimization for Exoskeleton Assistance} 
Human-in-the-loop~(HIL) optimization has been explored to optimize parameterized assistive torque profiles for specific locomotion modes according to the measurable objectives, including metabolic costs, kinematics metrics, and user preferences~\cite{slade2022personalizing}. 
An effective low-dimensional assistance parameterizations, such as gait phase-based controllers~\cite{ding2018human}, finite state impedance controllers~\cite{zhang2024toward}, and fixed assistive profiles~\cite{lim2023parametric} can facilitate efficient online optimization. 
However, the policy adaptation is constrained to predefined assistance structures, its effectiveness on community ambulation is limited. 
Sample-efficient online optimization of neural network-based exoskeleton control policies using limited real-world interaction data remains an open challenge. 
\vspace{-0.4cm} 
\section{Method}\label{sec:method}
\subsection{Framework Overview}\label{sec:formulation} 
A simulation platform was built in MuJoCo to simulate the dynamics of human-exoskeleton interaction on five commonly used terrains. 
A planar musculoskeletal model was utilized to simulate human biomechanics, which is actuated by 22 muscles~\cite{tan2025myoassist}. 
The ramp inclinations are set $+9^\circ$ for ascent and $-9^\circ$ for descent, and the stair riser height is set to 10.16\,cm (4\,in). 
As shown in Fig.~\ref{fig:method}, a generalizable exoskeleton control policy can be learned following three main stages. 
First, five human motor control policies are trained to reproduce the desired locomotion behaviors.  
Subsequently, five locomotion-specific hip exoskeleton control policies are jointly trained with the corresponding human motor control policies by RL as depicted in Section~\ref{sec:exo-control}. 
Without loss of the generality of proposed method, soft actor-critic~(SAC)~\cite{haarnoja2018soft} was utilized to learn both human motor control policies and exoskeleton control policies in simulation. 
Second, each learned locomotion-specific exoskeleton control policy is further optimized on the corresponding terrain as depicted in Section~\ref{sec:locomotion-specific-optimization}. 
Third, five fine-tuned locomotion-specific exoskeleton control policies serve as expert policies, and a composite exoskeleton control policy is defined using a gating network to blend their actions for mixed terrains, as depicted in Section~\ref{sec:blending}. 
The implementation details of the proposed method are summarized in 
Section~\ref{sec:training-details}. 

\subsection{Policies Pretraining in Simulation}\label{sec:exo-control}   
\subsubsection{Human Motor Control Policy Learning}\label{sec:human-control} 
Human motor control policies for five locomotion modes share the same neural network architecture and are trained using SAC. 
Each human motor control policy $\bpi_{\bphi_j}^h(\ba_t^{\mathrm{human}}|\bs_t^{\mathrm{human}})$ maps the human state $\bs_t^{\mathrm{human}}$ to the commands of muscle excitations $\ba_t^{\mathrm{human}} \in [0, 1]^{22}$. 
The human state $\bs_t^{\mathrm{human}}$ is fully observed in simulation and is defined as  
\ea{
\bs_t^{\mathrm{human}} = [\bo_t^{\mathrm{body}}, \bo_t^{\mathrm{ref}}] \in \mathbb{R}^{258} 
} 
where $\bo_t^{\mathrm{body}}\in\mathbb{R}^{148}$ consists of the generalized joint positions and velocities, actual muscle activations, and foot contact force. 
$\bo_t^{\mathrm{ref}}\in\mathbb{R}^{110}$ denotes the reference root and joint motion for the current control step and the next four control steps. 

The reward function for reproducing the desired human locomotion behavior is defined as: 
\begin{equation} 
\label{eq:human-reward}
\begin{aligned}
r_t^{\mathrm{human}} =\;&
k_{\mathrm{track}}r_t^{\mathrm{track}}
+k_{\mathrm{smooth}}r_t^{\mathrm{smooth}}\\
&+k_{\mathrm{effort}}r_t^{\mathrm{effort}}
+k_{\mathrm{body}}r_t^{\mathrm{body}}
\end{aligned} 
\end{equation} 
where $r_t^{\mathrm{track}}$ encourages the minimization of tracking errors in selected joint angles and velocities. 
$r_t^{\mathrm{smooth}}$ encourages the continuity of muscle activation. 
$r_t^{\mathrm{effort}}$ encourages the reduction of the muscle activation. 
$r_t^{\mathrm{body}}$ penalizes joint-limit forces, excessive foot loading, and deviations in pelvis orientation and angular velocity. 
$k_{\mathrm{track}}, k_{\mathrm{smooth}}, k_{\mathrm{effort}}, k_{\mathrm{body}}$ are corresponding coefficients. 
The reference joint angles and velocities are derived from the Camargo dataset~\cite{camargo2021comprehensive}. 

\subsubsection{Exoskeleton Control Policy Learning} 
Exoskeleton control policies $\bpi_{\btheta_j}^e(\ba_t^{\mathrm{exo}} | \bo_t^{\mathrm{exo}})$ for five locomotion modes share the same neural network architecture and are pretrained using SAC. 
All exoskeleton control policies share identical observation and action spaces and a reward formulation during the pretraining in simulation. 
To facilitate the sim-to-real transfer, the exoskeleton observation $\bo_t^{\mathrm{exo}}$ is measurable in the real world, defined as: 
\begin{equation} 
\bo_t^{\mathrm{exo}}=[h_t(q_t^L,q_t^R;\lambda),\;h_t(\omega_t^L,\omega_t^R;\lambda),\;h_t(\ba_{t-1}^{\mathrm{exo}};\lambda)]\in\mathbb{R}^{35} 
\end{equation} 
where $q_t^L, q_t^R$ denote the left and right thigh angles. $\omega_t^L,\omega_t^R$ denote the corresponding angular velocities. 
$h_t$ denotes a history of $\lambda$ samples ending at control step $t$. 

The output action is normalized into $\ba_t^{\mathrm{exo}} \in [-1,1]$. 
Inspired by \cite{lim2019delayed}, the bilateral hip motor commanded torque are derived as: 
\begin{equation} 
\btau_t^{\mathrm{cmd}} = [\tau_{R,t}^{\mathrm{cmd}},\tau_{L,t}^{\mathrm{cmd}}]= [\eta \ba_t^{\mathrm{exo}},-\eta \ba_t^{\mathrm{exo}}] 
\label{equ-command}  
\end{equation} 
where $\eta$ is the torque scale designed according to actual physical hardware. 
The exoskeleton assistance reward is defined as: 
\begin{equation} 
r_t^{\mathrm{exo}} = k_P P_t + k_\tau \|\btau_t^{\mathrm{hip}}\|^2 + k_\Delta\|\Delta\btau_t^{\mathrm{hip}}\|^2
\label{eq:assistance_reward} 
\end{equation} 
where energy preference coefficient $k_P$ controls the direction of mechanical energy exchange. 
Positive value is required for energy delivery and negative value is set for energy absorption.  
The actual power is estimated as follows: 
\begin{equation}  
P_t=\tfrac12 (\tau_t^R\omega_t^R + \tau_t^L\omega_t^L). 
\end{equation} 
Coefficients $k_\tau<0$ and $k_\Delta<0$ penalize magnitude of the actual hip torque $\btau_t^{\mathrm{hip}} = [\tau_t^R, \tau_t^L]$ and its change between control steps, $\Delta \btau_t^{\mathrm{hip}} = \btau_t^{\mathrm{hip}} - \btau_{t-1}^{\mathrm{hip}}$. 
\vspace{-0.4cm}  
\subsection{Locomotion-specific Online Optimization} 
\label{sec:locomotion-specific-optimization} 
Each pretrained exoskeleton control policy is fine-tuned online as the participant walks on the corresponding terrain. 
To improve sample efficiency, we introduce a local quadratic critic that estimates how small torque adjustments affect the expected return. 
Let $\ba_t^{\mathrm{exo}}$ denote the current actor's deterministic action and $\widetilde{\ba_t^{\mathrm{exo}}} = \ba_t^{\mathrm{exo}} + d$ is the perturbed action. 
The local state-action value is approximated by 
\ea{
Q_{\bpsi}(\bo_t^{\mathrm{exo}},\widetilde{\ba_t^{\mathrm{exo}}})=&Q_{\bpsi}^{\mathrm{base}}(\bo_t^{\mathrm{exo}},\ba_t^{\mathrm{exo}})\\
&+G_{\bpsi}(\bo_t^{\mathrm{exo}},\ba_t^{\mathrm{exo}})d
+H_{\bpsi}(\bo_t^{\mathrm{exo}},\ba_t^{\mathrm{exo}})d^2. 
\label{eq:local_critic} 
} 
where $Q_{\bpsi}^{\mathrm{base}}$ denotes the base critic network reloaded from the pretrained policies in simulation to estimate the state-action value. 
An additional coefficient network was added to estimate the linear and quadratic coefficients $G_{\bpsi}$ and $H_{\bpsi}$. 

The local quadratic critic network is trained in two steps. 
First, the coefficient network is updated using paired action perturbations. 
At each update step, $\ba_t^{\mathrm{exo}}+\delta$ and $\ba_t^{\mathrm{exo}}-\delta$ are evaluated using the human musculoskeletal model while all other commands remain fixed. 
The resulting segment returns, $R_+$ and $R_-$, include the effect of each perturbation on subsequent torque-change penalties. 
With $R_0$ denoting the unperturbed return, the targets for updating $G_{\bpsi}$ and $H_{\bpsi}$ are defined as: 
\begin{equation} 
G^\star=\frac{R_+-R_-}{2\delta},\qquad
H^\star=\frac{R_++R_--2R_0}{2\delta^2}. 
\end{equation} 

Second, with $G_{\bpsi}$ and $H_{\bpsi}$ held fixed, the base critic $Q_{\bpsi}^{\mathrm{base}}(\bo_t^{\mathrm{exo}},\ba_t^{\mathrm{exo}})$ is updated using the Bellman equation same with SAC~\cite{haarnoja2018soft} as follows: 
\begin{equation} 
Q_t^{\mathrm{base}\star} = r_t^{\mathrm{exo}}+\gamma
\left[\min_{i=1,2}\bar{Q}_i^{\mathrm{base}}(\bo',\ba')
-\alpha\log\bpi_{\btheta_j}^e(\ba'|\bo')\right]
\label{eq:bellman} 
\end{equation} 
where $\bo'=\bo_{t+1}^{\mathrm{exo}}$, $\ba' \sim \bpi_{\btheta_j}^e(\cdot|\bo')$, and $\bar{Q}_i^{\mathrm{base}}$ denotes the target quadratic critic. $\gamma$ and $\alpha$ are the discount factor and entropy coefficient, respectively. 
The actor network is subsequently updated using the quadratic critic in~(\ref{eq:local_critic}). 
\begin{figure*}[htbp] 
\centering 
\setlength{\abovecaptionskip}{-0.04cm}  
\includegraphics[width=0.85\textwidth]{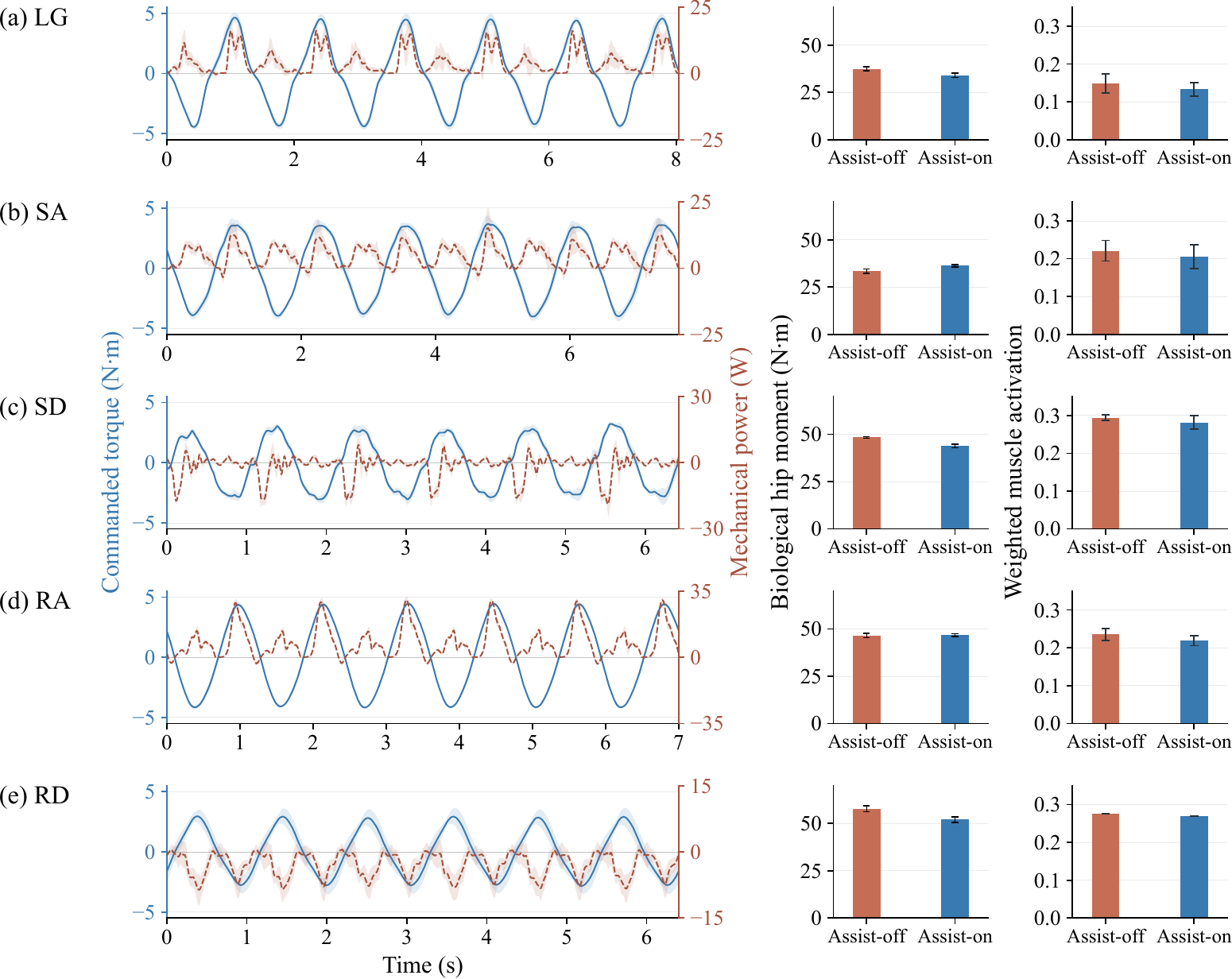} 
\caption{
Performance of exoskeleton assistance for right limb across five locomotion modes. The first column shows commanded torque and mechanical power. 
The second and the third columns show the mean absolute biological hip moment and weighted muscle activation under two conditions, respectively. 
}
\label{fig:sim_assistance}  
\vspace{-0.6cm} 
\end{figure*} 
\subsection{Expert Policy Blending for Mixed-Terrain Walking}\label{sec:blending} 
The five locomotion-specific exoskeleton control policies obtained through online optimization serve as expert policies. 
As depicted in Fig.~\ref{fig:method}, a composite exoskeleton control policy is defined by blending five expert policies using an MLP-based gating network. 
The expert policies remain fixed while the gating network is trained using locomotion mode labels. 
At each control step $t$, each expert policy $\bpi_{\overline{\btheta_j}}^e(\bo_t^{\mathrm{exo}})$ outputs the deterministic action. The blended action is computed as: 
\begin{equation} 
\label{eq:expert_blending} 
\bmu_{\bxi}(\bo_t^c)=\sum\nolimits_{j=1}^{5} \bomega_{j,t}\,\bpi_{\overline{\btheta_j}}^e(\bo_t^{\mathrm{exo}}) 
\end{equation} 
where $\bomega_{j,t}$ denotes the blending weight assigned to expert policy $j$, obtained from the softmax output layer of the gating network. 
The observation is augmented as
$\bo_t^c = [\bo_t^{\mathrm{exo}}, h_t(\bz_t; \lambda)] \in \mathbb{R}^{42}$. 
$\bz_t$ denotes the height of the swing foot relative to the stance foot given $\lambda=7$. 
The commanded torque can be derived according to (\ref{equ-command}). 

The training dataset $\md = \{(\bo_m^c, y_m)\}_{m=0}^M$ is constructed according to human walking data across mixed terrains. 
For each observation $\bo_m^c$, the label $y_m \in \{1, \ldots, 5\}$ is determined according to the detected locomotion mode. 
The parameter $\bxi$ of the gating network is optimized by minimizing the cross-entropy loss over a minibatch of $N$ samples as follows: 
\begin{equation} 
\mathcal{L}_{\mathrm{gate}}(\bxi)=-1/N\sum\nolimits_{n=1}^{N}\log w_{y_n, n}. 
\label{eq:gate_loss} 
\end{equation}  
\vspace{-0.6cm}  
\subsection{Training Procedure}\label{sec:training-details}  
\subsubsection{Policies Pretraining in Simulation} \label{sec:simulation} 
A human motor control policy was first trained to walk on the level ground~(LG) as shown in Fig.~\ref{fig:method}(a). Afterwards, another four human motor control policies for ramp ascent~(RA), ramp descent~(RD), stair ascent~(SA), and stair descent~(SD) were initialized from the policy for level ground given the corresponding reference motion. 
For each locomotion mode, the human motor control policy was first pretrained without external assistance and then jointly trained with an exoskeleton control policy. 
During joint training, the human and exoskeleton control policies were updated using their respective rewards in (\ref{eq:human-reward}) and (\ref{eq:assistance_reward}). 
\subsubsection{Real-World Optimization} 
\label{sec:locomotion-specific-optimization-training} 
The locomotion-specific exoskeleton control policy was initialized using the pretrained policy in simulation. 
One participant walking on all locomotion modes and mixed terrains to construct the training data for online optimizing of five expert policies and the gating network as shown in Fig.~\ref{fig:method}(b) and Fig.~\ref{fig:method}(c). 
Finally, the learned composite policy in (\ref{eq:expert_blending}) will be deployed on physical exoskeleton hardware.       
\vspace{-0.2cm}
\section{Simulation Results}\label{sec:simulation_results} 
\subsection{Setups for Policies Pretraining and Evaluation} 
Following the implementation depicted in Section~\ref{sec:training-details}, five locomotion-specific exoskeleton control policies were pretrained in simulation, each operating at a control frequency of 30\,Hz. 
The reward coefficients and hyperparameters used for simulation pretraining are summarized in Table~\ref{tab:implementation}, with $\lambda$ set to 7. 
The pretrained policies were evaluated from three perspectives. 
First, we examined whether the learned locomotion-specific policies could inject mechanical energy during ascent and absorb energy during descent. The commanded torques and mechanical power were calculated for each locomotion mode. 
Second, we investigated the effects of the resulting exoskeleton assistance on muscle activation and biological hip moments. 
Third, we compared the vertical ground reaction force~(GRF) over the first 100\,ms after touchdown across three conditions: Assist-off, DOFC, and Assist-on~(Ours). 
\subsection{Assistance Performance across Five Locomotion Modes} 
\begin{figure}[!t] 
\centering 
\setlength{\abovecaptionskip}{-0.04cm}  
\includegraphics[width=\linewidth]{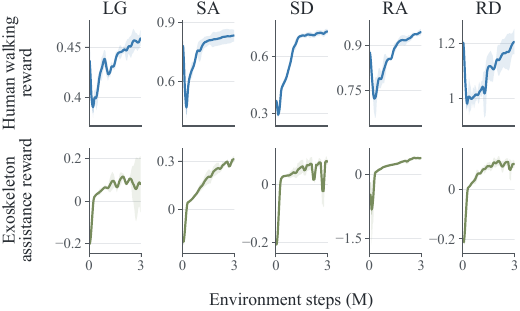}
\caption{
Performance across five locomotion modes in simulation. 
The top and bottom rows show the human walking reward and exoskeleton assistance reward, respectively. 
Solid lines represent the mean rewards across three random seeds, and shaded regions indicate one standard deviation. 
}
\label{fig:sim_reward} 
\vspace{-0.4cm}  
\end{figure}

The episodic exoskeleton assistance reward and human walking reward of five locomotion modes during joint training are presented in Fig.~\ref{fig:sim_reward}. 
The commanded torques and corresponding mechanical powers generated by the pretrained exoskeleton control policies are presented in the first column of Fig.~\ref{fig:sim_assistance}. 
Distinct mechanical power profiles were observed across different locomotion modes. 
The exoskeleton primarily delivered mechanical energy during level-ground walking, ramp ascent, and stair ascent, while absorbing mechanical energy during ramp and stair descent. 
The second and third column of Fig.~\ref{fig:sim_assistance} compare the biological hip moments and weighted muscle activation between the Assist-off and Assist-on conditions. 
Compared with Assist-off, the learned exoskeleton assistance reduced weighted muscle activation by $10.2\%$, $7.1\%$, $4.2\%$, $6.8\%$, and $2.6\%$ during LG, SA, SD, RA, and RD, respectively. 
\begin{figure}[!t]
\centering 
\setlength{\abovecaptionskip}{-0.04cm}  
\includegraphics[width=\columnwidth]{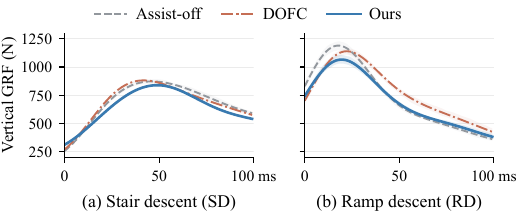}
\caption{ 
Mean vertical GRF during the first 100\,ms after touchdown during three assistance conditions~(Assist-off, DOFC, and Ours) during stair descent and ramp descent. 
} 
\label{fig:sim_response} 
\vspace{-0.7cm} 
\end{figure} 
\begin{table}[!t]
\centering
\caption{Hyper-parameters} 
\label{tab:implementation}
\small
\renewcommand{\arraystretch}{1.08}
\begin{tabular*}{\columnwidth}{@{}l@{\extracolsep{\fill}}r@{}}
\hline
\textbf{Parameter} & \textbf{Value} \\
\hline
\multicolumn{2}{@{}l}{\textit{I. Policy Pretraining in Simulation}}\\ 
Physics integration rate & 1200\,Hz \\
Torque scale $\eta$ & 5\,N$\cdot$m \\
Motion tracking coefficient $k_{\mathrm{track}}$ & $ 4.0 $ \\
Activation continuity coefficient $k_{\mathrm{smooth}}$ & $ 0.1 $ \\
Muscle effort coefficient $k_{\mathrm{effort}}$ & $ -0.1 $ \\
Body constraints coefficient $k_{\mathrm{body}}$ & $ -1.0 $ \\ 
Mechanical power coefficient $k_P$ (LG, RA, SA) & $0.12$ \\
Mechanical power coefficient $k_P$ (RD, SD) & $-0.12$ \\
Torque magnitude coefficient $k_\tau$ & $-0.005$ \\
Torque variation coefficient $k_\Delta$ & $-20$ \\
\hline 
\multicolumn{2}{@{}l}{\textit{II. Locomotion-specific Online Optimization}} \\
Exoskeleton power coefficient $k_P$ (LG, RA, SA) & $0.12$ \\
Exoskeleton power coefficient $k_P$ (RD, SD) & $-0.12$ \\
Torque perturbation amplitude $\eta\delta$ & $\mathcal{U}[0.025,0.09]$\,N$\cdot$m \\
Target critic network learning rate & $0.05$ \\
\hline 
\multicolumn{2}{@{}l}{\textit{III. Expert Policy Blending}}\\
Gating network learning rate & $0.001$ \\
\hline
\end{tabular*}
\end{table}  
The measured vertical GRF was filtered by a fourth-order zero-phase Butterworth low-pass filter with a cut-off frequency of 20\,Hz. 
For ramp and stair descent, the peak vertical GRF was averaged across 150–210 steps collected over 30 trials per locomotion mode, first for each leg separately and then across both legs. 
Compared with Assist-off, the proposed method reduced mean peak vertical GRF by $12.1\%$ during stair descent and $10.3\%$ during ramp descent (Fig.~\ref{fig:sim_response}). 
The mean vertical GRF over the first 100,ms after touchdown was also reduced by 13.4\% and 8.2\% during stair and ramp descent, respectively. 
\vspace{-0.3cm}  
\section{Experimental Validation}\label{subsec-human-study} 
\subsection{Experimental Setups}
\subsubsection{Hip Exoskeleton System}\label{sec-system} 
\begin{figure}[!t] 
\centering 
\setlength{\abovecaptionskip}{-0.04cm}   
\includegraphics[width=0.9\columnwidth]{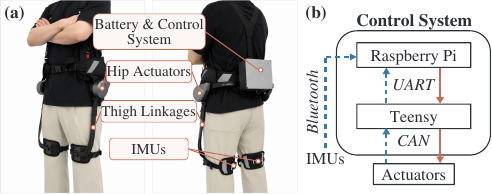}
\caption{
Hip exoskeleton system. 
(a)~Front and rear views. 
(b)~The Raspberry Pi~5 receives IMU data via Bluetooth and computes assistive torque commands at 100\,Hz. The Teensy~4.1 receives the commands via UART and transmits them to actuators via CAN. 
} 
\label{fig:exo-deployment} 
\vspace{-0.6cm}  
\end{figure}

The bilateral hip exoskeleton shown in Fig.~\ref{fig:exo-deployment} weighs 3.2\,kg and uses two quasi-direct-drive Brushless DC motors~(WGG6013-9, SteadyWin, China) to assist hip flexion and extension.  
Each actuator can provide a maximum joint torque of 29.45 Nm.  
Two wearable IMUs~(Chenyi Technology, China) measure bilateral hip kinematics. 
The composite exoskeleton control policy is deployed on a Raspberry Pi~5 and operates at 100 Hz. 
\subsubsection{Experimental Protocol and Evaluation Metrics}  
Participants performed walking across five locomotion modes to construct training datasets. 
During locomotion-specific online optimization, the pretrained exoskeleton control policies operated at 100\,Hz. 
The reward coefficients and hyper-parameters of the second stage are summarized in Table~\ref{tab:implementation}. 
With the optimized expert policies fixed, the gating network was further optimized using walking data collected across five locomotion modes and their transitions. 
Net mechanical work per step was calculated as time integral of the summed mechanical powers at the left and right hip joints. 
Positive and negative values indicate energy delivery and absorption, respectively. 
To quantify assistance continuity during locomotion mode transitions, the 95th percentile of the absolute rate of change of commanded torque was calculated over the first two steps following each terrain transition. 
\begin{figure}[!t] 
\centering 
\setlength{\abovecaptionskip}{-0.04cm}   
\includegraphics[width=\columnwidth]{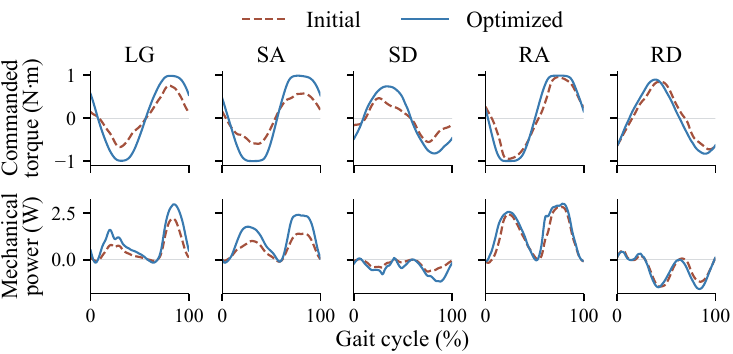}
\caption{ 
Commanded torque~(top) and corresponding mechanical power~(bottom) across five locomotion modes before and after locomotion-specific online optimization across three random seeds. 
} 
\label{fig:personalization-waveforms} 
\vspace{-0.4cm}   
\end{figure}  
\begin{figure}[!t] 
\centering 
\setlength{\abovecaptionskip}{-0.04cm}  
\includegraphics[width=\columnwidth]{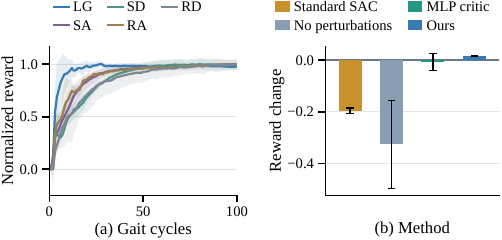}
\caption{
Performance of locomotion-specific online optimization. 
(a)~Evaluation rewards of our method across five locomotion modes. 
(b)~Evaluation reward changes across different optimization methods, averaged across five locomotion modes and three random seeds. 
}
\label{fig:terrain-personalization} 
\vspace{-0.6cm} 
\end{figure} 
\vspace{-0.3cm}   
\subsection{Performance of Locomotion-specific Online Optimization}\label{subsec-single-terrain} 
The commanded torques and corresponding mechanical power of right hip before and after online optimization were demonstrated in Fig.~\ref{fig:personalization-waveforms}. 
The results reflected the refined exoskeleton assistance after online optimization. 
Fig.~\ref{fig:terrain-personalization}(a) shows that the exoskeleton assistance rewards~(normalized to the range of $[0,1]$) of all locomotion-specific exoskeleton control policies have converged after online optimization for 100 gait cycles. 
The reward change was calculated according to the initial policy and optimized policy after 100 gait cycles. 
The mean reward change over 15 times was plotted in Fig.~\ref{fig:terrain-personalization}(b), which validated the improved reward change of our method. 
An ablation study was conducted to evaluate the improved performance of the proposed method by comparing it with three baseline methods.
Standard SAC improved reward in two of the 15 runs and had a mean change of $-0.19620$. 
Without paired action perturbations, all three terms of the quadratic critic were trained solely at the replayed action. 
The mean evaluation reward change at 100 gait cycles was $-0.32667$. 
With paired action perturbations retained, a direct MLP critic without quadratic critic was trained using the Bellman target at $d=0$ and segment return differences at $d=\pm\delta$. The mean evaluation reward change was $-0.00717$. 
\begin{figure}[!t] 
\centering 
\setlength{\abovecaptionskip}{-0.00cm}  
\includegraphics[width=\linewidth]{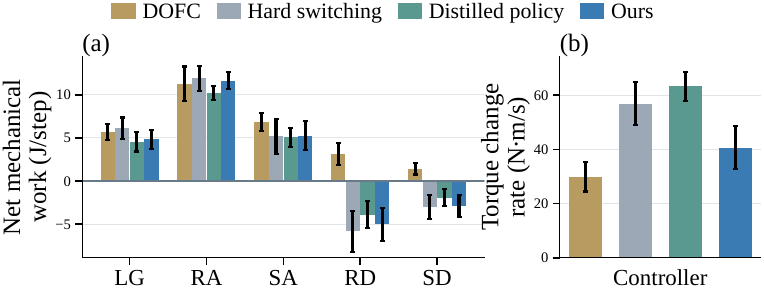}
\caption{
Exoskeleton assistance performance across five locomotion modes. 
(a)~Average net mechanical work per step for each locomotion mode. 
(b)~Average torque rate over 80 locomotion modes transitions. 
}
\label{fig:controller-comparison} 
\vspace{-0.6cm}  
\end{figure}  
\subsection{Assistance Performance across Five Locomotion Modes} 
The composite policy was compared with three baselines controllers: 
\textit{Baseline \#1 (DOFC)}: it employed the control law in \cite{lim2019delayed} for each participant across five locomotion modes. 
\textit{Baseline \#2 (Hard Switching)}: A single expert policy was selected based on the recognized locomotion mode, which is inspired by the use of detected locomotion modes to select assistance in \cite{moon2025realtime}. 
\textit{Baseline \#3 (Distilled Policy)}: Five expert exoskeleton control policies were distilled into a single policy following the implementation in \cite{yuan2026uniexo}. 
For a fair comparison, the peak torque command was set to \(8\,\mathrm{N{\cdot}m}\) for all controllers. 

During walking across multiple locomotion modes, as shown in Fig.~\ref{fig:controller-comparison}(a), the composite policy delivered positive net mechanical work during walking on level ground, stair ascent and ramp ascent, while absorbing energy during stair descent and ramp descent. 
The composite policy yielded mean net mechanical work of $-2.88$\,J/step during stair descent and $-5.00$\,J/step during ramp descent, compared with the positive net mechanical work $+1.45$ and $+3.10$\,J/step generated by DOFC.
The distilled policy produced the same direction of net mechanical work as our composite policy across five locomotion modes. 
As shown in Fig.~\ref{fig:controller-comparison}(b), the composite policy achieved a lower torque rate~(40.70\,N\,m/s) than hard switching~(56.87\,N\,m/s) and the distilled policy~(63.37\,N\,m/s), demonstrating the smooth assistance transition as DOFC~(29.83\,N\,m/s).
\begin{figure}[!t] 
\centering 
\setlength{\abovecaptionskip}{-0.06cm}  
\includegraphics[width=\linewidth]{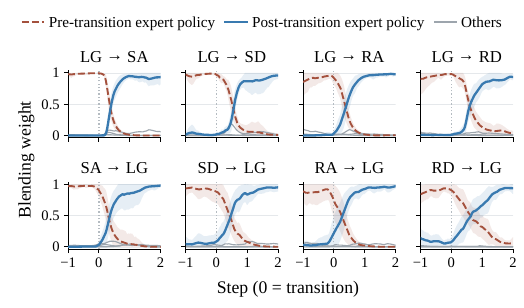}
\caption{
Blending weights during mixed-terrain walking. The top and bottom rows show transitions from level ground to stairs or ramps and from stairs or ramps to level ground, respectively. 
} 
\label{fig:transition-weights}  
\vspace{-0.6cm}  
\end{figure}  

We validated the effectiveness of learned gating network to accommodate the transition across multiple locomotion modes. 
The estimated swing onset of the first step on the new terrain was considered as step zero. 
Fig.~\ref{fig:transition-weights} illustrates the blending weights under two types of transitions including two steps around both sides of step zero. 
The expert policies for ramp descent or stair ascent was assigned the highest weight within one step after entry into ramp descent or ramp ascent. 
Therefore, the change of blending weights validate the smooth transition within one step. 
\vspace{-0.4cm} 
\subsection{Human-Subject Evaluation of Community Ambulation}\label{subsec-uneven-terrain} 
The metabolic benefits of the composite exoskeleton control policy were evaluated by comparing net metabolic power between two assistance conditions along a continuous mixed-terrain walking route. 
\subsubsection{Participants and Experimental Protocol} 
Five participants completed the metabolic assessment
(age $27.1 \pm 4.0$~years, height $173.6 \pm 3.2$~cm,
and body mass $68.8 \pm 9.1$~kg, all reported as mean $\pm$ SD). 
They gave written informed consent to
a protocol approved by Institutional Review Board of Lingnan University (EC138/2526). 
All participants completed an exoskeleton familiarization session before testing. 
The experiment was conducted along a fixed route lasting approximately 6 min, consisting of level ground, ramp ascent and descent, stair ascent and descent, uneven terrain, and their transitions~(see Fig.~\ref{fig:method}(c)). 
 
Two assistance conditions were evaluated: walking while wearing the exoskeleton with assistance disabled~(Assist-off) and walking while wearing the exoskeleton with the assistance provided by the composite policy~(Assist-on). The same walking route was used for both conditions. 
The experimental protocol began with 5 min of quiet standing to establish resting metabolic power. 
Each walking trial lasted approximately 6-min. 
The two assistance conditions were tested in a random order.  
At least 5 min of rest was provided between walking trials, with additional rest when necessary. 

\subsubsection{Metabolic Measurements} 
A portable metabolic system~(K5, COSMED, Italy) was used
to measure oxygen consumption and carbon dioxide production in mixing-chamber mode. 
Respiratory data collected in mixing-chamber mode over the final 4 min of each trial was averaged to calculate gross metabolic power normalized by body mass as: 
\begin{equation}
P_{\mathrm{met}} =
(0.278\dot{V}_{O_2}
+0.075\dot{V}_{CO_2})/{m},
\label{eq:metabolic_power} 
\end{equation}  
where $\dot{V}_{O_2}$ and $\dot{V}_{CO_2}$
denote the mean oxygen consumption and
carbon dioxide production rates (mL/min),
respectively, and $m$ denotes body mass (kg). 
The resting metabolic power measured during
quiet standing was subtracted to obtain
net metabolic power (W/kg).  
\subsubsection{Metabolic Performance}  
\begin{figure}[!t] 
\centering 
\setlength{\abovecaptionskip}{-0.00cm}  
\includegraphics[width=0.9\linewidth]{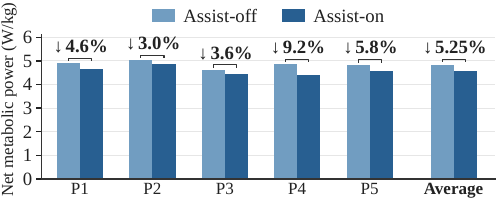}
\caption{
Net metabolic power of five participants during mixed-terrain walking under Assist-off and Assist-on conditions. 
}
\label{fig:net_metabolic_rate} 
\vspace{-0.7cm} 
\end{figure}

As shown in Fig.~\ref{fig:net_metabolic_rate}, 
the mean net metabolic power decreased from $4.84 \pm 0.15$,W/kg in the Assist-off condition to $4.59 \pm 0.19$,W/kg in the Assist-on condition. 
The percentage reduction in net metabolic power was calculated for each participant relative to their corresponding Assist-off condition. Across the five participants, the mean reduction was $5.25 \pm 2.44\%$~(mean $\pm$ SD). 
These results demonstrate the metabolic benefit of the composite exoskeleton control policy during mixed-terrain walking. 
\vspace{-0.4cm} 
\section{Discussion} 
This work focused on the integration of sim-to-real RL and real-world optimization for community ambulation. 
\vspace{-0.4cm} 
\subsection{Sim-to-real RL for Multiple Locomotion Modes} 
The effectiveness of five locomotion-specific exoskeleton control policies learned using SAC for were demonstrated by the measured mechanical power and muscle activation reductions. 
In \cite{luo2024experiment,barati2026end}, the exoskeleton control policy learned  from the level ground walking in simulation, were zero-shot deployed for walking on level ground, stair ascent, and slope ascent, with their effectiveness validated by the reduction of net metabolic rate. 
In \cite{end2027yang}, a generalizable exoskeleton control policy was learned by interacting with the universal tracking policy. Assistance performance was only validated by level ground walking, incline walking, and high-speed locomotion. 
Existing RL-based exoskeleton control policies usually resulting in the degraded performance on stair descent and ramp descent were not addressed. 
Within our framework, an energy-aware reward function was designed to encourage the locomotion-specific mechanical energy demands. 
The reduction of vertical GRF demonstrates its effectiveness of reducing human load on stair descent or ramp descent compared to DOFC~\cite{lim2019delayed}. 
The reductions in muscle activation observed during both ascent and descent suggest that effective exoskeleton assistance is not necessarily associated with mechanical energy delivery. 
These findings highlight the importance of locomotion-specific mechanical energy regulation in exoskeleton control policy learning for community ambulation. 
\vspace{-0.4cm} 
\subsection{Generalizable Assistance via Expert Policy Blending} 
Generalizable exoskeleton assistance has been investigated through biological joint moment estimation, future joint angle prediction, and simulation-based universal tracking policy~\cite{molinaro2024task},\cite{end2027yang},\cite{xiong2026future},\cite{liu2026exotraj}. 
However, all aforementioned methods rely on large training datasets, including users and locomotion modes. 
The generalization performance of \cite{molinaro2024task}\cite{xiong2026future}\cite{liu2026exotraj} largely depends on the generality of labeled training datasets. 
By contrast, our method only requires the reference motion for five commonly used locomotion modes. The composite exoskeleton control policy was further optimized using a gating network and five expert policies. 
Our metabolic rate for community ambulation following a fixed walking route validates it effectiveness for both locomotion modes transitions and unseen uneven terrains. 

Domain randomization was used in previous papers to mitigate the uncertainty during the sensor measurement for policy deployment. 
However, it cannot address the individual differences of adapting to the exoskeleton assistance. 
In this work, online optimization is proposed to further address the remaining gap of simulation-based policies for effective the exoskeleton assistance. 
Task-independent online optimization methods were investigated for adapting parameterized assistive policies for different locomotion modes~\cite{zhang2024toward}. 
Most existing online optimization methods rely on well deigned assistive policy, which were mainly parameterized by estimated gait phase~\cite{ding2018human,slade2022personalizing}. 
Our method optimized locomotion-specific assistive torque profile for five commonly used locomotion modes using real-world walking data. 
The ablation study have demonstrated the improved sample-effciency performance of the proposed local quadratic critic network.  
\vspace{-0.4cm} 
\subsection{Limitation and Future Work} 
Community ambulation typically involves variations in self-selected walking speeds. The proposed method may yield suboptimal assistance under varying walking speeds because the human motor control policies were not explicitly trained to accommodate speed variations. Future work will integrate the proposed method with speed-adaptive exoskeleton control policy learning~\cite{li2026learning} to accommodate both walking speed variations and transitions across multiple locomotion modes. 
On the other hand, our online optimization primarily focuses on physiological feedback to refine exoskeleton assistance across multiple locomotion modes and mixed terrains. However, individual user preferences, which reflect user-specific movement characteristics and assistance demands, have not been explicitly incorporated into the online optimization process. 
Future work will investigate continuous preference-based online optimization~\cite{liu2026personalized} to enable the optimized exoskeleton assistance across multiple locomotion modes. 
\vspace{-0.4cm}  
\section{Conclusion}\label{sec-conclusion} 
This work presented a framework of learning a generalizable hip exoskeleton control policy for community ambulation. 
Five locomotion-specific exoskeleton control policies were initially learned in musculoskeletal simulation using an energy-aware reward function to accommodate distinct mechanical energy demands across locomotion modes. Reductions in muscle activation demonstrated the effectiveness of the learned assistance policies in simulation. The pretrained policies were subsequently refined through locomotion-specific online optimization using limited real-world walking data. A composite exoskeleton control policy was further constructed by blending the optimized expert policies through a gating network trained using mixed-terrain walking data.  Experimental results demonstrated the effectiveness of the composite policy in regulating mechanical energy delivery and absorption while facilitating smooth assistance across locomotion mode transitions.  Human-subject experiments involving five able-bodied participants further demonstrated an average reduction of 5.25\% in net metabolic power relative to the Assist-off condition during mixed-terrain walking. These findings highlight the potential of the proposed framework for providing effective exoskeleton assistance during community ambulation.    
\vspace{-0.4cm}  
\bibliographystyle{IEEEtran}   
\bibliography{
IEEEabrv,
utils/hil_optimization_references, 
utils/my_references, 
utils/reference 
}   

\end{document}